\pdfoutput=1
\documentclass[11pt,onecolumn]{cleantechnicalreport}

\usepackage[authoryear,sort&compress,round]{natbib}
\usepackage{hybridfrontmatter}

\usepackage{array}
\usepackage{multirow}

\hypersetup{
  colorlinks=true,
  linkcolor=ReportTheme,
  citecolor=ReportTheme,
  urlcolor=ReportAccent!90!black,
  pdfauthor={Yifei Li, Zhehao Yin, Jie Yan, Zhensu Sun},
  pdftitle={SWE-Quant: Benchmarking Coding Agents on Real-World Quantitative Finance Tasks},
  pdfsubject={Quantitative Finance, Software Engineering Benchmarks, Coding Agents},
  pdfkeywords={SWE-Quant, Coding Agents, Quantitative Finance, Benchmark}
}

\newcounter{swelogomissing}
\newcommand{\swelogomissing}[1]{%
  \stepcounter{swelogomissing}%
  \typeout{[SWE-Quant] logo MISSING: #1 (skipped)}%
}
\newcommand{\swelogclaude}{\IfFileExists{figures/claude.png}{\,\raisebox{-0.18\height}{\includegraphics[height=0.86em]{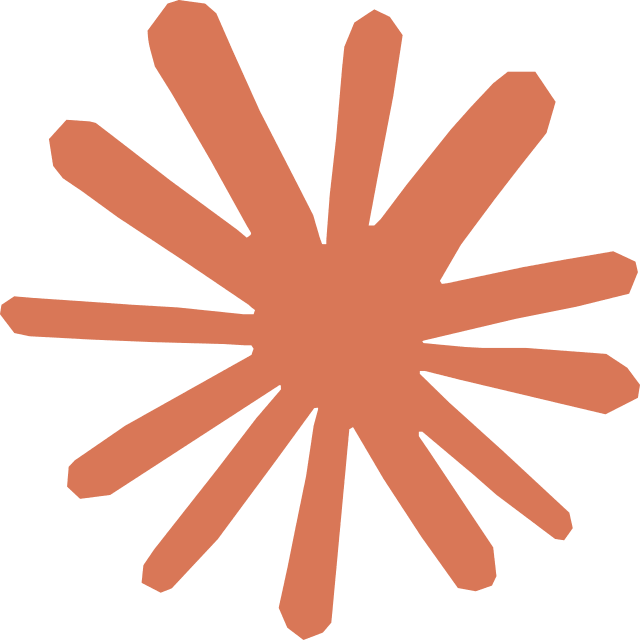}}}{\swelogomissing{figures/claude.png}}}
\newcommand{\swelogopenai}{\IfFileExists{figures/openai.png}{\,\raisebox{-0.18\height}{\includegraphics[height=0.86em]{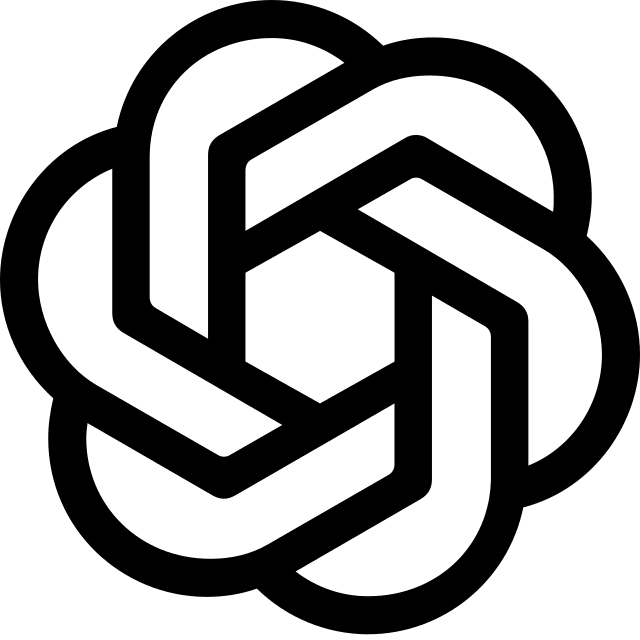}}}{\swelogomissing{figures/openai.png}}}
\newcommand{\swelogqwen}{\IfFileExists{figures/qwen.png}{\,\raisebox{-0.18\height}{\includegraphics[height=0.86em]{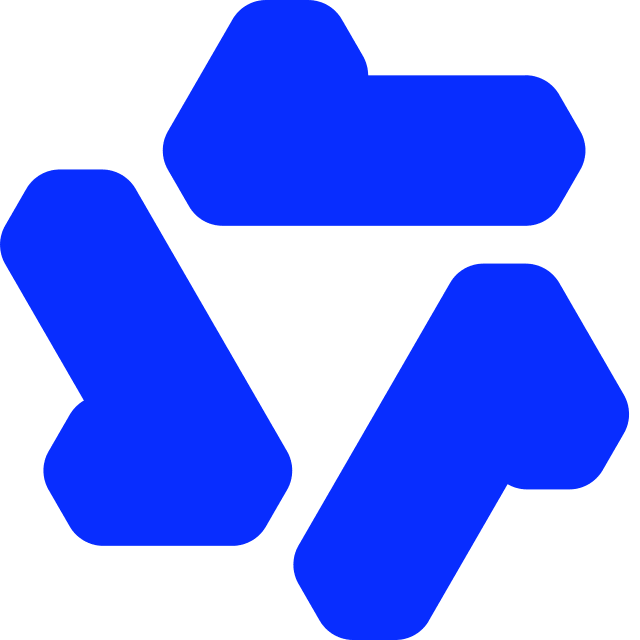}}}{\swelogomissing{figures/qwen.png}}}
\newcommand{\swelogseed}{\IfFileExists{figures/seed.png}{\,\raisebox{-0.18\height}{\includegraphics[height=0.86em]{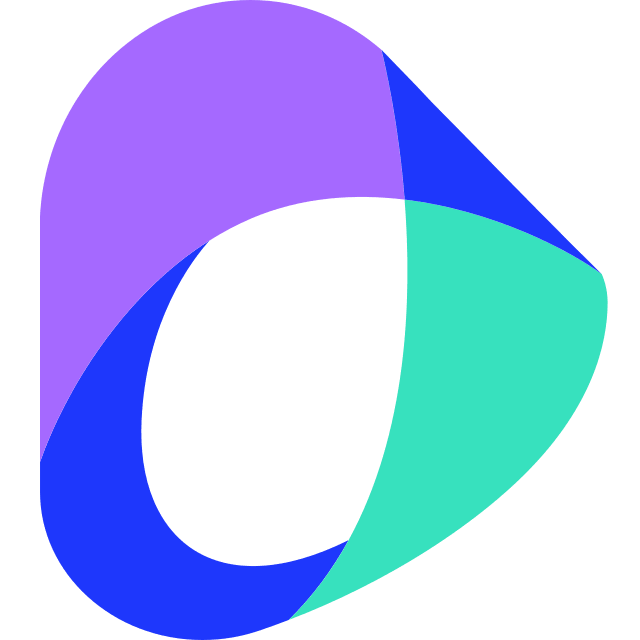}}}{\swelogomissing{figures/seed.png}}}
\newcommand{\swelogdeepseek}{\IfFileExists{figures/deepseek.png}{\,\raisebox{-0.18\height}{\includegraphics[height=0.86em]{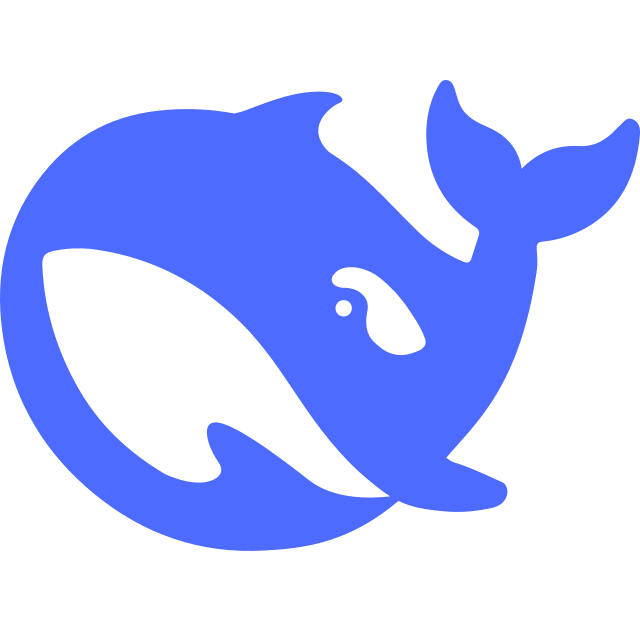}}}{\swelogomissing{figures/deepseek.png}}}
\newcommand{\swelogminimax}{\IfFileExists{figures/minimax.png}{\,\raisebox{-0.18\height}{\includegraphics[height=0.86em]{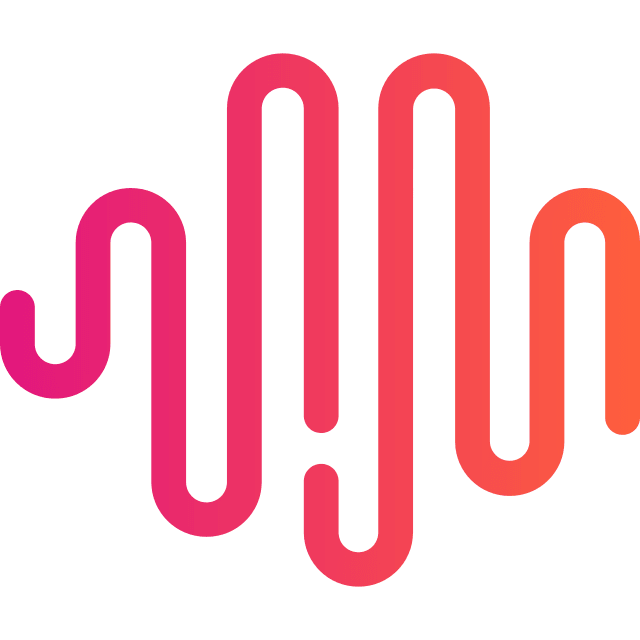}}}{\swelogomissing{figures/minimax.png}}}
\newcommand{\swelogkimi}{\IfFileExists{figures/kimi.png}{\,\raisebox{-0.18\height}{\includegraphics[height=0.86em]{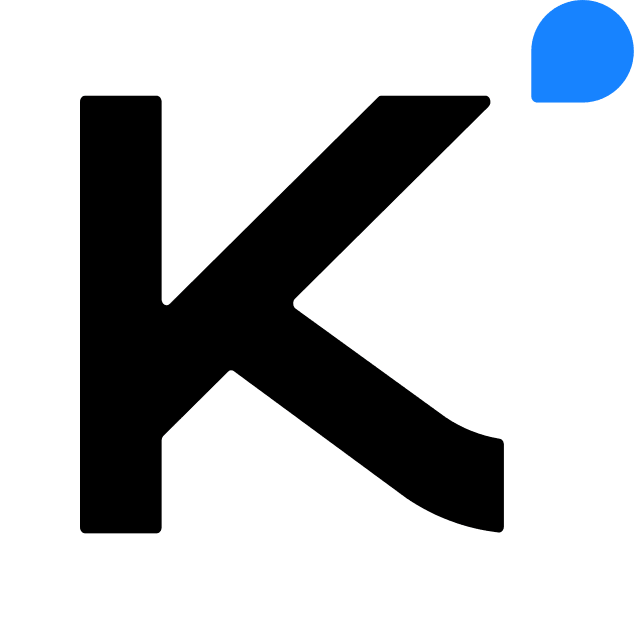}}}{\swelogomissing{figures/kimi.png}}}
\newcommand{\swelogglm}{\IfFileExists{figures/glm.png}{\,\raisebox{-0.18\height}{\includegraphics[height=0.86em]{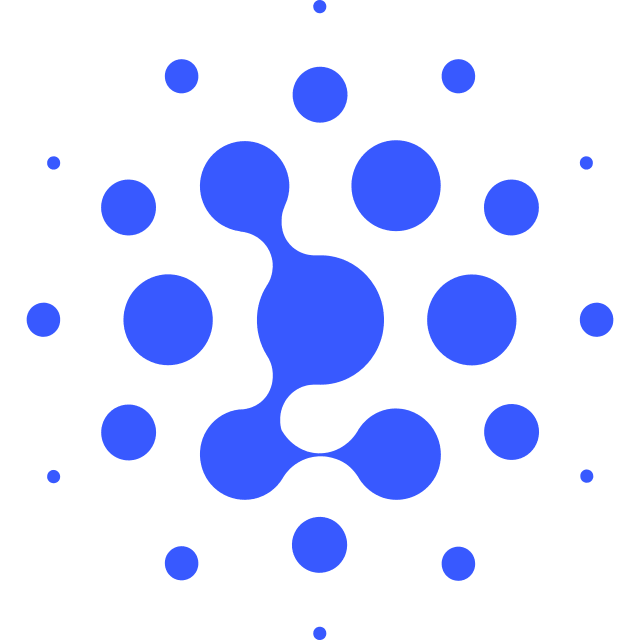}}}{\swelogomissing{figures/glm.png}}}
\newcommand{\swelogsensetime}{\IfFileExists{figures/sensetime_official_en.png}{\includegraphics[height=6.2mm]{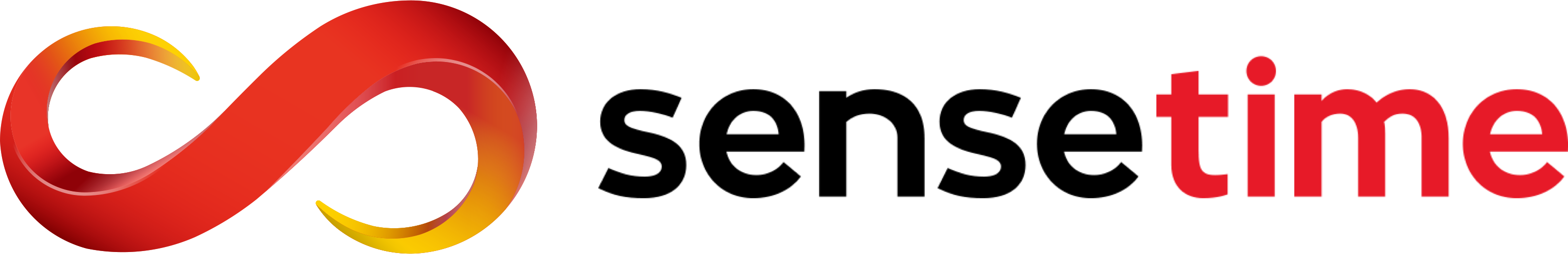}}{\swelogomissing{figures/sensetime_official_en.png}}}
\newcommand{\mlogo}[1]{%
  \ifcsname swelog#1\endcsname\csname swelog#1\endcsname\else\swelogomissing{#1.png (undefined)}\fi}
\AtEndDocument{%
  \typeout{[SWE-Quant] ============================================}%
  \typeout{[SWE-Quant] inline model logos skipped: \arabic{swelogomissing}}%
  \typeout{[SWE-Quant] a non-zero count means the logo PNGs never reached the build tree}%
  \typeout{[SWE-Quant] ============================================}%
}

\newcommand{\subheadrow}[2]{%
  \rowcolor{black!7}\multicolumn{#1}{c}{\rule[-2.8pt]{0pt}{11.2pt}\textit{\textbf{#2}}}%
}

\newcommand{\numTasks}{200}
\newcommand{\numRepos}{12}
\newcommand{\numPillars}{5}
\newcommand{\totalFtwoP}{6,932}
\newcommand{\totalPtwoP}{19,915}
\newcommand{\totalTests}{26,847}
\newcommand{\meanGoldLines}{93.2}
\newcommand{\medGoldLines}{42.5}
\newcommand{\meanGoldFiles}{1.89}
\newcommand{\multiFilePct}{40.5}
\newcommand{\meanPromptWords}{135.2}
\newcommand{\sepDecPct}{95.5}

\newcommand{\numCompletedModels}{19}
\newcommand{\numFamilies}{8}
\newcommand{\resSolAll}{53.5}

\newcommand{\resOpusFiveFiveAll}{52.0}
\newcommand{\resMinAll}{31.0}
\newcommand{\unionResolvedCnt}{129}
\newcommand{\unionResolvedPct}{64.5}
\newcommand{\unsolvedAllCnt}{71}
\newcommand{\unsolvedAllPct}{35.5}

\title{\textsc{SWE-Quant}: Benchmarking Coding Agents on\\Real-World Quantitative Finance Tasks}
\author[1,*,$\spadesuit$]{Yifei Li}
\author[2,*]{Zhehao Yin}
\author[2]{Jie Yan}
\author[3,$\dagger$]{Zhensu Sun}
\affil[1]{MAYU Lab}
\affil[2]{SenseTime Research}
\affil[3]{Singapore Management University}

\reportleftbrand{\swelogsensetime}
\reportauthornote{$^{*}$ Equal contribution.\quad $^{\spadesuit}$ Work done during an internship at SenseTime Research.\quad $^{\dagger}$ Corresponding author.}
\reportcontact{\href{mailto:yiflee001@gmail.com}{yiflee001@gmail.com}, \href{mailto:yinzhehao@sensetime.com}{yinzhehao@sensetime.com}, \href{mailto:zssun@smu.edu.sg}{zssun@smu.edu.sg}}

\begin{abstract}
As autonomous coding agents achieve strong performance in general software engineering, they are increasingly adopted across quantitative research and trading systems.
Unlike general software bugs that surface as explicit crashes, quantitative defects often fail silently: code executes and yields plausible outputs while violating mathematical, statistical, or economic assumptions, undermining research validity and capital safety.
Yet existing repository-level benchmarks focus on general-purpose software infrastructure, leaving quantitative engineering reliability unmeasured.
To fill this gap, we introduce \textsc{SWE-Quant}, a PR-grounded benchmark of \numTasks{} real-world 2026 tasks across \numRepos{} institutional quantitative repositories and \totalTests{} executable tests, evaluated offline under fail-closed grading with audited contracts.
Across \numCompletedModels{} models from \numFamilies{} families, even the strongest frontier models resolve under 60\% of tasks, with 72.0\% of failures arising from silent quantitative or regression violations versus 9.7\% general SE errors, confirming a persistent reliability gap in quantitative software engineering.
The \textsc{SWE-Quant} dataset will be publicly released upon acceptance.
\end{abstract}

\begin{document}

\maketitle

\section{Introduction}
\label{sec:intro}

\begin{figure}[t]
\centering
\includegraphics[width=0.74\textwidth]{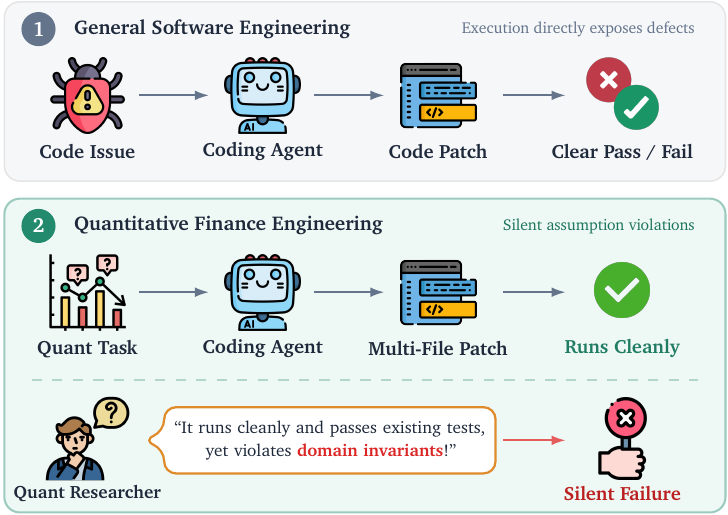}
\caption{Comparison between general software engineering, where execution directly exposes defects, and quantitative finance engineering, where runnable patches can pass existing checks yet silently violate mathematical or economic invariants.}
\label{fig:hero}
\end{figure}

Autonomous coding agents powered by frontier large language models (LLMs) are becoming routine tools for software engineering and empirical scientific research.
In quantitative finance and empirical economics, researchers increasingly rely on coding agents to build and maintain production libraries for alpha factor evaluation, convex portfolio optimization, econometric volatility modeling, stochastic-volatility pricing, and backtesting or execution systems.
In these workflows, translating natural-language specifications into code that satisfies implicit \emph{quantitative and economic assumptions} directly determines research quality: a subtle accounting or statistical defect silently corrupts backtest Sharpe ratios, invalidates empirical inference, and introduces capital risk.

Repository-level benchmarks pioneered by \textsc{SWE-bench}~\citep{jimenez2024swebench} and its successors~\citep{chowdhury2024swebenchverified,yang2025swebenchmultimodal,zan2025multiswebench,zhang2025swebenchlive} established a verifiable evaluation model by sourcing tasks from real GitHub pull requests (PRs) and grading patches against upstream unit and regression tests (\texttt{FAIL\_TO\_PASS} and \texttt{PASS\_TO\_PASS}).
This PR-grounded, execution-based formulation offers strong naturalness, objective verification, and continual temporal updatability.
However, existing repository-level SWE benchmarks focus primarily on general-purpose software infrastructure such as web frameworks, documentation generators, and CLI utilities.
How reliably coding agents ground specifications into code when repository maintenance is tightly coupled with quantitative finance and economic invariants remains largely untested.

\begin{figure}[t]
\centering
\includegraphics[width=\textwidth]{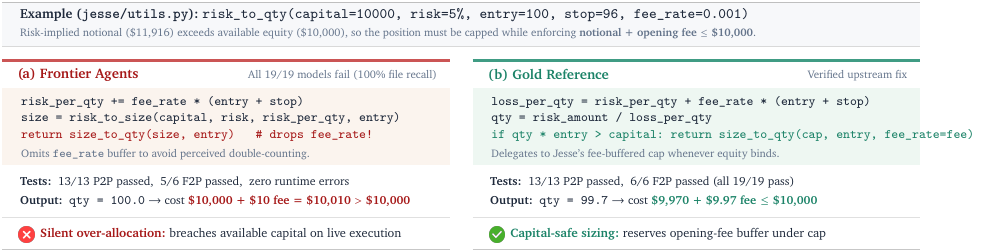}
\caption{Real-world example of a silent execution failure. All 19 evaluated models pass local stop-loss tests yet drop the opening-fee buffer under a binding capital cap, silently producing an order that exceeds available equity (\$10,010 $>$ \$10,000).}
\label{fig:case_study}
\end{figure}

Two domain properties distinguish quantitative software engineering from general infrastructure maintenance (Figure~\ref{fig:hero}).
Quantitative defects routinely appear as \emph{silent semantic failures}: a patch compiles cleanly, raises no runtime exceptions, returns arrays or DataFrames of the expected shape, and passes existing regression tests, yet violates an economic or statistical definition.
In live execution (Figure~\ref{fig:case_study}), for instance, omitting the opening-fee buffer at a capital cap passes local tests yet silently sizes an order exceeding available equity; in factor research (\texttt{alphalens-49}), reporting a quantile spread as \texttt{upper - lower} represents a 200\% rather than 100\% gross-leverage book, silently doubling factor returns; and in econometrics (\texttt{arch-1013}), using centered ($n-1$) rather than uncentered ($n$) degrees of freedom biases adjusted $R^2$.
In addition, production quantitative libraries couple mathematical modeling with multi-file architecture, spanning 2D alternating-direction-implicit (ADI) PDE boundary mass conservation, Dupire local-volatility inversion~\citep{dupire1994pricing}, ADMM risk-budgeting solvers, Newey--West HAC inference~\citep{newey1987hac}, and fee- and leverage-aware execution accounting.

To address this gap, we introduce \textbf{\textsc{SWE-Quant}}, an execution-verified, repository-level benchmark for quantitative finance.
\textsc{SWE-Quant} comprises \numTasks{} tasks sourced exclusively from real 2026 GitHub commits (\sepDecPct{}\% from September--December 2026) across \numRepos{} institutional repositories spanning \numPillars{} quantitative pillars, verified by \totalTests{} executable tests (\totalFtwoP{} F2P, \totalPtwoP{} P2P) inside an offline, read-only, two-container fail-closed Docker sandbox.
Reference patches average \meanGoldLines{} changed lines (median \medGoldLines{}, \multiFilePct{}\% multi-file), nearly $3\times$ the mean edit size of \textsc{SWE-bench} (32.8 lines).

To ensure benchmark reliability, every task passes a three-pillar verification pipeline (\emph{Solvability}, \emph{Integrity}, and \emph{Specificity}) adapted from \citet{merrill2026terminalbench}: we verify bidirectional base and gold execution offline, enforce strict container isolation, and audit agent failure trajectories to remove underspecified public-interface traps without altering tests or leaking solutions.

Under a unified evaluation protocol across \numCompletedModels{} models from \numFamilies{} families, resolution rates span \resMinAll{}\%--\resSolAll{}\% (top tier \resOpusFiveFiveAll{}\%--\resSolAll{}\%), leaving \unsolvedAllPct{}\% of tasks unsolved by any model.
Unlike early repository benchmarks where locating target files was a primary bottleneck~\citep{jimenez2024swebench}, agents on \textsc{SWE-Quant} achieve 87--98\% gold-file recall on non-empty failures (96--98\% for leading models).
Instead, our failure attribution across all 2,157 failed trajectories shows that 72.0\% of failures stem from silent mathematical, financial, temporal, or regression violations (47.3\% pure silent quantitative defects with zero P2P regressions), compared to only 9.7\% general syntax or API errors.

Our contributions are as follows:
\begin{enumerate}
    \item We introduce \textsc{SWE-Quant}, a high-quality benchmark of \numTasks{} real 2026 tasks across \numRepos{} institutional quant repositories and \totalTests{} tests under offline fail-closed grading.
    \item We evaluate \numCompletedModels{} frontier models from \numFamilies{} families under a unified protocol, revealing substantial headroom with the top frontier model achieving only \resSolAll{}\% Pass@1 (\unsolvedAllPct{}\% unsolved).
    \item We uncover how quantitative coding diverges from general SE and analyze 2,157 failures, showing that 72.0\% stem from silent quantitative or regression violations despite 87--98\% file recall.
\end{enumerate}

\begin{figure}[t]
\centering
\definecolor{cPort}{HTML}{3B7CB8}
\definecolor{cFact}{HTML}{1E8A6E}
\definecolor{cExec}{HTML}{D97706}
\definecolor{cEcon}{HTML}{6366F1}
\definecolor{cPde}{HTML}{DC4C64}
\newcommand{\pdot}[1]{\textcolor{#1!88}{\raisebox{0.05ex}{\small$\bullet$}}}
\begin{minipage}[b]{0.49\textwidth}
\centering
\includegraphics[width=0.94\linewidth]{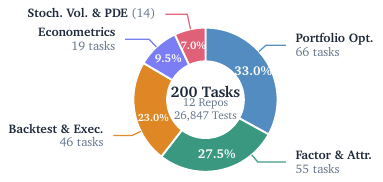}
\caption{Task distribution across five quantitative pillars.}
\label{fig:composition}
\end{minipage}\hfill%
\begin{minipage}[b]{0.48\textwidth}
\centering
\scriptsize
\setlength{\tabcolsep}{3.0pt}
\renewcommand{\arraystretch}{1.42}
\resizebox{\linewidth}{!}{%
\begin{tabular}{@{}lccccc@{}}
\toprule
\textbf{Pillar} & \textbf{Repos} & \textbf{Tasks} & \textbf{Avg / Med LOC} & \textbf{Multi-File} & \textbf{Tests} \\
\midrule
\pdot{cPort}\ Portfolio Opt. & 2 & 66 & 117.4 / 53.0 & 42.4\% & 12,464 \\
\pdot{cFact}\ Factor \& Attr. & 5 & 55 & 68.7 / 40.0 & 36.4\% & 2,371 \\
\pdot{cExec}\ Backtest \& Exec. & 3 & 46 & 71.7 / 27.5 & 39.1\% & 2,509 \\
\pdot{cEcon}\ Econometrics & 1 & 19 & 97.7 / 13.0 & 26.3\% & 9,095 \\
\pdot{cPde}\ Stoch.\ Vol.\ \& PDE & 1 & 14 & 139.4 / 156.5 & 71.4\% & 408 \\
\midrule
\textbf{Total / Avg} & \textbf{12} & \textbf{200} & \textbf{93.2 / 42.5} & \textbf{40.5\%} & \textbf{26,847} \\
\bottomrule
\end{tabular}%
}
\captionof{table}{Structural statistics per quantitative pillar.}
\label{tab:composition}
\end{minipage}
\end{figure}

\section{The \textsc{SWE-Quant} Benchmark}
\label{sec:benchmark}

This section describes how \textsc{SWE-Quant} is formulated, constructed, verified, and composed to evaluate coding agents on real-world quantitative finance and empirical economics repositories.

\subsection{Task Formulation}
\label{sec:formulation}

Each task instance in \textsc{SWE-Quant} consists of four core components: (1) a pre-configured offline Docker environment checking out a quantitative repository $R$ at its verified pre-fix commit $c_{\text{base}}$ with pinned scientific dependencies; (2) a self-contained natural-language task specification $S$ (averaging \meanPromptWords{} words) describing the target quantitative behavior and public interface requirements; (3) a held-out upstream test suite $T_{\text{eval}}$ partitioned into \texttt{FAIL\_TO\_PASS} (F2P) and \texttt{PASS\_TO\_PASS} (P2P) assertions, protected during agent execution by a forbidden-path policy; and (4) the upstream developer gold patch serving as the verified reference solution.

Given the execution environment and task specification $S$, an agent must autonomously inspect the codebase, implement the required mathematical, financial, or architectural changes, and export a patch.
Agent execution and evaluation run in two isolated containers: Container~1 enforces \texttt{{-}{-}network none}, a read-only root filesystem (with only \texttt{/workspace/repo} writable), 2 vCPUs, and 4\,GB RAM, with future git history and $T_{\text{eval}}$ removed; step and wall-clock budgets are specified in Section~\ref{sec:protocol}.
Container~2 starts from a clean image snapshot, applies the agent's \texttt{prediction.patch} together with $T_{\text{eval}}$, and executes \texttt{pytest} fail-closed: an instance is resolved if and only if the patch applies cleanly, 100\% of F2P and P2P assertions pass, and zero collection, import, or timeout errors occur.
Unlike general software engineering tasks where defects typically surface as explicit exceptions or crashes, an agent on \textsc{SWE-Quant} observes only crash-free execution and pre-existing P2P suites during development, whereas the hidden F2P suite---authored by quantitative repository maintainers and vetted by domain practitioners---directly asserts the underlying mathematical, statistical, temporal, and capital-accounting invariants, converting silent semantic faithfulness into deterministic execution verification.

\subsection{Benchmark Construction and Verification}
\label{sec:construction}
\label{sec:verification}

\begin{figure}[t]
\centering
\includegraphics[width=\textwidth]{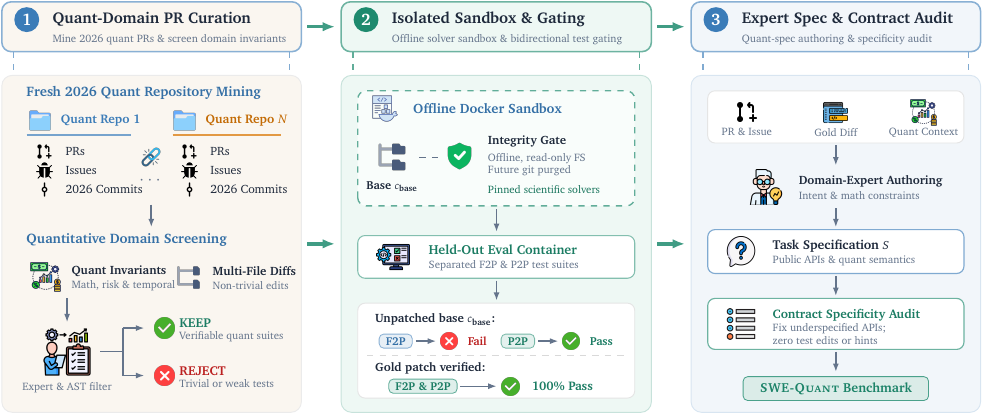}
\caption{Overview of the \textsc{SWE-Quant} construction and verification framework, comprising three core stages: quantitative PR curation, isolated dual-container gating, and expert specification auditing.}
\label{fig:pipeline}
\end{figure}

Figure~\ref{fig:pipeline} illustrates our three-stage construction and verification pipeline, which progresses from fresh quantitative PR curation to offline dual-container gating and expert specification auditing.

\paragraph{Stage 1: Quant-Domain PR Curation.}
We mine real merged commits and pull requests exclusively from 2026 across actively maintained, permissively licensed Python quantitative finance repositories.
This design is informed by an earlier 54-task single-repository pilot on pre-2026 historical PRs in \texttt{microsoft/qlib}~\citep{yang2020qlib}, where frontier models resolved over 90\% of localized historical fixes while narrow unit tests failed to catch intentionally inverted ranking or mixed weighting conventions.
Accordingly, we enforce 2026-only recency, multi-repository breadth, and strict quantitative domain screening: through AST-based structural filtering and review by practitioners with over three years of quantitative research and trading experience, we exclude documentation, formatting, and weakly tested changes, retaining only substantive tasks grounded in mathematical, risk, econometric, temporal, or execution invariants with dense upstream test suites.

\paragraph{Stage 2: Isolated Sandbox and Bidirectional Gating.}
For each retained candidate, we build a reproducible offline Docker image pinning scientific and optimization dependencies (\texttt{cvxpy}, \texttt{scipy}, \texttt{statsmodels}, \texttt{numba}, \texttt{clarabel}) and check out a clean pre-fix repository state $c_{\text{base}}$ with future git commits, gold patches, and held-out tests purged from the agent-facing container.
We then enforce bidirectional offline solvability gating in the separated grading container (Container~2): a candidate is accepted only if the unpatched base commit $c_{\text{base}}$ fails 100\% of F2P tests while passing 100\% of P2P tests, and applying the upstream gold patch passes 100\% of both F2P and P2P suites deterministically without network access.

\paragraph{Stage 3: Expert Specification and Contract Audit.}
Raw upstream pull requests, issue threads, and commit messages are frequently fragmented, implicit, or implementation-oriented.
Drawing on the source PR, issue context, and domain semantics, these quantitative practitioners draft and audit each verified instance from the \emph{pre-fix perspective} into a self-contained natural-language specification $S$ describing the observable failure, intended mathematical or economic behavior, and public API constraints without prescribing implementation details.
All solution-specific artifacts---including gold patches, post-fix commits, and test-patch metadata---are stripped from agent-facing inputs.
Finally, to ensure that hidden tests evaluate genuine quantitative correctness rather than undocumented interface details, we perform trajectory-driven specificity auditing~\citep{merrill2026terminalbench} on frontier failure logs: whenever upstream tests depend on public API signatures, dataclass fields, or exception contracts omitted from the initial specification, we refine only the specification to restore contract completeness, with zero edits to upstream tests or gold patches and zero solution hints (Appendix~\ref{app:calibration}).

\subsection{Benchmark Composition}
\label{sec:composition}

\textsc{SWE-Quant} comprises \numTasks{} verified tasks drawn from \numRepos{} institutional Python quantitative libraries spanning five pillars (Figure~\ref{fig:composition} and Table~\ref{tab:composition}): portfolio optimization and risk (\texttt{skfolio}, \texttt{OptimalPortfolios}), systematic factor and attribution analytics (\texttt{QuantInvestStrats}, \texttt{alphalens-\allowbreak reloaded}, \texttt{empyrical-\allowbreak reloaded}, \texttt{pyfolio-\allowbreak reloaded}, \texttt{qlib}), backtesting and brokerage execution (\texttt{freqtrade}, \texttt{jesse}, \texttt{alpaca-py}), econometric modeling (\texttt{arch}), and stochastic-volatility PDE pricing (\texttt{StochVolModels}).

\paragraph{Freshness and Structural Complexity.}
All \numTasks{} tasks originate from real commits merged between February 3 and December 6, 2026, with \sepDecPct{}\% (191/\numTasks{}) from September--December 2026, minimizing pretraining contamination while supporting continual temporal refreshes as upstream libraries evolve.
Across the benchmark, Container~2 executes \totalTests{} assertions (\totalFtwoP{} F2P with median 7, and \totalPtwoP{} P2P with median 27, backed by 30,391 test-patch lines).
Reference patches average \meanGoldLines{} changed lines (median \medGoldLines{}, p75 113, p90 259, max 689) across \meanGoldFiles{} files, with \multiFilePct{}\% (81/\numTasks{}) requiring multi-file coordination (Table~\ref{tab:composition}), reaching 139.4 mean lines and 71.4\% multi-file edits in \emph{Stochastic Volatility \& PDE}.

\paragraph{Representative Quantitative Workflows.}
Tasks span the full institutional research-to-execution stack.
In alpha research (\texttt{skfolio}), tasks require implementing Quadratic Spectral HAC inference and Wild Bootstrap calibration for overlapping-horizon IC evaluation across more than 100 F2P assertions.
In derivative pricing (\texttt{StochVolModels}), tasks require converting instantaneous Dupire local variance into interval-effective pricing buckets over non-uniform expiries while preserving arbitrage-free market repricing.
In live execution and accounting (\texttt{jesse}), tasks require reconciling fee-buffered position sizing under binding capital caps and ensuring leveraged futures valuation accounts for unrealized PnL without double-counting across margin paths.

\section{Experimental Setup}
\label{sec:setup}
\label{sec:protocol}

\begin{table}[t]
\centering
\caption{Overall Pass@1 and per-task efficiency of all nineteen evaluated models on \textsc{SWE-Quant} under a unified 50-step, 1,200\,s protocol. Cap (\%) denotes the share of runs reaching the step or time limit; bold marks the best value per metric.}
\label{tab:main_results}
\footnotesize
\setlength{\tabcolsep}{5.0pt}
\renewcommand{\arraystretch}{1.06}
\resizebox{\textwidth}{!}{%
\begin{tabular}{@{}lcccccccc@{}}
\toprule
\multirow{2}{*}{\textbf{Model}} & \multicolumn{3}{c}{\textbf{Pass@1 (\%) $\uparrow$}} & \multirow{2}{*}{\shortstack{\textbf{Avg.\ Input}\\\textbf{Tokens $\downarrow$}}} & \multirow{2}{*}{\shortstack{\textbf{Avg.\ Output}\\\textbf{Tokens $\downarrow$}}} & \multirow{2}{*}{\shortstack{\textbf{Avg.}\\\textbf{Steps $\downarrow$}}} & \multirow{2}{*}{\shortstack{\textbf{Avg.}\\\textbf{Time (s) $\downarrow$}}} & \multirow{2}{*}{\shortstack{\textbf{Cap}\\\textbf{(\%) $\downarrow$}}} \\
\cmidrule(lr){2-4}
 & Overall & Single-file & Multi-file & & & & & \\
\midrule
\subheadrow{9}{Closed-source Models (13)} \\
Claude Fable 5.1\mlogo{claude} & 48.5 & 57.1 & 35.8 & 1.01M & 18.17K & 24.1 & 473.4 & 15.5 \\
Claude Opus 5.5\mlogo{claude} & 52.0 & 60.5 & 39.5 & 0.45M & 10.38K & 15.2 & 352.8 & 10.0 \\
Claude Sonnet 5\mlogo{claude} & 40.5 & 53.8 & 21.0 & 1.40M & 21.99K & 33.9 & 530.7 & 39.0 \\
Claude Haiku 5.5\mlogo{claude} & 46.0 & 58.0 & 28.4 & 2.23M & 56.35K & 43.6 & 701.5 & 66.0 \\
GPT-6.2-Astra\mlogo{openai} & 53.0 & 61.3 & \textbf{40.7} & 0.31M & 4.45K & 13.7 & 219.2 & 3.5 \\
GPT-6.2-Sol\mlogo{openai} & \textbf{53.5} & \textbf{62.2} & \textbf{40.7} & 0.33M & 7.75K & 14.5 & 259.2 & 1.0 \\
GPT-5.6-Luna\mlogo{openai} & 45.0 & 57.1 & 27.2 & \textbf{0.14M} & \textbf{3.74K} & \textbf{11.4} & \textbf{171.1} & \textbf{0.0} \\
Qwen3.8-Max\mlogo{qwen} & 43.0 & 55.5 & 24.7 & 0.97M & 22.06K & 44.1 & 850.1 & 82.0 \\
Qwen3.7-Max\mlogo{qwen} & 38.5 & 49.6 & 22.2 & 1.06M & 16.55K & 39.4 & 363.4 & 37.0 \\
Qwen3.6-Plus\mlogo{qwen} & 35.0 & 46.2 & 18.5 & 1.32M & 16.81K & 44.0 & 516.7 & 60.5 \\
Seed-2.1-Pro\mlogo{seed} & 44.0 & 55.5 & 27.2 & 0.97M & 17.70K & 35.1 & 831.2 & 60.5 \\
Seed-2.1-Turbo\mlogo{seed} & 41.5 & 52.1 & 25.9 & 0.74M & 14.50K & 34.3 & 741.8 & 35.5 \\
Seed-2.1-Lite\mlogo{seed} & 40.0 & 52.9 & 21.0 & 0.88M & 16.04K & 39.9 & 680.4 & 55.0 \\
\midrule
\subheadrow{9}{Open-source Models (6)} \\
DeepSeek-V4.1-Flash\mlogo{deepseek} & 47.5 & 58.0 & 32.1 & 1.15M & 20.33K & 35.5 & 665.9 & 48.5 \\
MiniMax-M4\mlogo{minimax} & 44.5 & 58.8 & 23.5 & 1.26M & 32.67K & 44.6 & 646.1 & 74.0 \\
Kimi-K3.1-Pro\mlogo{kimi} & 43.5 & 56.3 & 24.7 & 0.85M & 18.29K & 26.5 & 844.7 & 49.0 \\
GLM-5.2\mlogo{glm} & 41.5 & 53.8 & 23.5 & 1.37M & 27.83K & 43.2 & 718.0 & 66.0 \\
Qwen3.6-35B-A3B\mlogo{qwen} & 33.0 & 45.4 & 14.8 & 1.38M & 16.49K & 44.9 & 229.3 & 62.5 \\
Qwen3.5-27B-A3B\mlogo{qwen} & 31.0 & 42.9 & 13.6 & 1.24M & 17.39K & 44.1 & 255.1 & 62.5 \\
\bottomrule
\end{tabular}%
}
\end{table}

\paragraph{Agent Scaffold.}
In interactive coding benchmarks, model capability and scaffold engineering are easily confounded because vendor-specific harnesses often embed model-tailored prompts, specialized search tools, or retry heuristics~\citep{merrill2026terminalbench}.
To provide a controlled, model-neutral evaluation environment, we run every model through a unified minimal single-tool harness exposing only a \texttt{shell} command interface inside Container~1.
Given the task specification $S$, the agent inspects files, modifies repository code, and runs local tests strictly through shell commands (with a 90\,s per-command timeout and 20\,KB tail-truncated output).
If a model terminates without invoking a tool while \texttt{git diff} remains empty, the harness issues up to two neutral continuation prompts.

\paragraph{Models and Execution Protocol.}
All models run under an identical frozen budget of 50 tool calls, 1,200 seconds (20 minutes) wall-clock time per task, and 16,384 max completion tokens per turn, with agent configurations kept fixed across all tasks.
Each model operates through its native tool-calling interface; reasoning-enabled models use their standard high-reasoning mode and preserve multi-turn reasoning state across tool calls.
Transient transport or rate-limit errors are retried automatically without altering prompts or budgets.
We evaluate \numCompletedModels{} closed- and open-source models across \numFamilies{} families (OpenAI, Anthropic, ByteDance Seed, Alibaba Qwen, DeepSeek, MiniMax, Moonshot Kimi, and Zhipu GLM) in Tables~\ref{tab:main_results} and~\ref{tab:pillar_results}.

\paragraph{Evaluation Metrics.}
We evaluate all models on the same frozen \numTasks{}-task benchmark and report Pass@1 (\%) as the primary effectiveness metric, counting an instance as resolved if and only if the exported patch applies cleanly and passes 100\% of held-out F2P and P2P assertions under fail-closed Container~2 grading.
To expose structural and domain-specific bottlenecks, we further stratify Pass@1 by single-file versus multi-file scope and across all five quantitative pillars.
To characterize interaction efficiency and budget regimes, we additionally report five per-task metrics: Avg.\ Input Tokens, Avg.\ Output Tokens, Avg.\ Steps (shell tool calls), Avg.\ Time (s), and Cap (\%) (the share of instances reaching the 50-step or 1,200\,s limit; capped runs still export the current workspace \texttt{git diff} for standard Container~2 grading, so hitting the cap is not mutually exclusive with passing).

\section{Experimental Results}
\label{sec:results}

\begin{figure}[t]
\centering
\includegraphics[width=\textwidth]{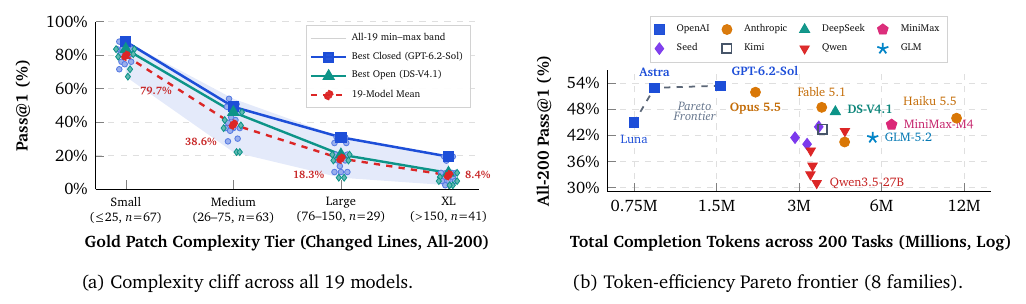}
\caption{Resolution rates across reference-patch complexity tiers (a) and Pass@1 versus completion-token trade-offs (b) across nineteen evaluated models.}
\label{fig:complexity_pareto}
\end{figure}

\subsection{Main Results}
\label{sec:main_results}

Table~\ref{tab:main_results} summarizes end-to-end Pass@1 and efficiency across all \numCompletedModels{} evaluated models (13 closed-source and 6 open-source across \numFamilies{} families) on the frozen \numTasks{}-task benchmark.
\textsc{SWE-Quant} remains challenging well below saturation: whereas frontier coding agents now routinely achieve high resolution rates on general-purpose Python repository benchmarks, even the strongest model on \textsc{SWE-Quant}---GPT-6.2-Sol---reaches only 53.5\% overall Pass@1 (107/200) and 40.7\% on multi-file tasks, confirming that quantitative finance engineering imposes substantial domain-specific barriers.
Across all \numCompletedModels{} models, overall Pass@1 spans 31.0\%--53.5\% in three clear strata: a leading closed-source frontier led by GPT-6.2-Sol (53.5\%), GPT-6.2-Astra (53.0\%), Claude Opus 5.5 (52.0\%), and Claude Fable 5.1 (48.5\%); a competitive mid-tier spanning 40.0\%--47.5\% led on the open-source side by DeepSeek-V4.1-Flash (47.5\%), MiniMax-M4 (44.5\%), Kimi-K3.1-Pro (43.5\%), and GLM-5.2 (41.5\%) alongside closed-source Claude Haiku 5.5 (46.0\%), GPT-5.6-Luna (45.0\%), Seed-2.1-Pro (44.0\%), Qwen3.8-Max (43.0\%), Seed-2.1-Turbo (41.5\%), Claude Sonnet 5 (40.5\%), and Seed-2.1-Lite (40.0\%); and a lower tier spanning 31.0\%--38.5\% across earlier or lighter Qwen releases.
Within individual model families, \textsc{SWE-Quant} cleanly tracks generational and scale progression---rising monotonically from open-source Qwen3.5-27B-A3B (31.0\%) and Qwen3.6-35B-A3B (33.0\%) through closed-source Qwen3.6-Plus (35.0\%) and Qwen3.7-Max (38.5\%) to Qwen3.8-Max (43.0\%, +12.0\,pp), and from Seed-2.1-Lite (40.0\%) through Seed-2.1-Turbo (41.5\%) to Seed-2.1-Pro (44.0\%).
Notably, leading open-source models remain highly competitive on single-file fixes (MiniMax-M4 58.8\%, DeepSeek-V4.1-Flash 58.0\%), narrowing the gap to top closed-source models (60.5\%--62.2\%), before separating sharply on multi-file tasks.
Across all \numCompletedModels{} models, the combined union resolves \unionResolvedCnt{}/200 tasks (\unionResolvedPct{}\%), leaving \unsolvedAllCnt{}/200 (\unsolvedAllPct{}\%) unsolved by every evaluated family.

\subsection{Complexity and Multi-File Scaling}
\label{sec:complexity}

Patch complexity and multi-file coordination drive steep accuracy cliffs.
Figure~\ref{fig:complexity_pareto}(a) stratifies resolution rates by reference patch size across All-200 tasks.
On \emph{Small} localized fixes ($\le$25 lines, $n=67$), twelve of nineteen models cluster tightly at 80.6\%--88.1\% (and every model clears 67.2\%).
As implementation scope grows, accuracy drops sharply and inter-model separation widens: on \emph{Large} tasks (76--150 lines, $n=29$), top models achieve 27.6\%--31.0\% versus 10.3\%--20.7\% for mid-tier models; on \emph{XL} tasks ($>$150 lines, $n=41$), GPT-6.2-Sol and Claude Opus 5.5 reach 19.5\%, doubling DeepSeek-V4.1-Flash (9.8\%) and quadrupling Qwen3.8-Max and GLM-5.2 (4.9\%).
Multi-file coordination amplifies this divide (Table~\ref{tab:main_results}): moving from single-file ($n=119$) to multi-file ($n=81$) tasks lowers Pass@1 by 20.6--21.4\,pp for top models (60.5\%--62.2\% $\rightarrow$ 39.5\%--40.7\%) and by 25.9--35.4\,pp across mid-tier and open-source models (e.g., MiniMax-M4 58.8\% $\rightarrow$ 23.5\%, GLM-5.2 53.8\% $\rightarrow$ 23.5\%).
Partitioning all \numTasks{} tasks into three empirical difficulty tiers confirms a steep monotonic gradient (Figure~\ref{fig:difficulty_localization}(a)): median gold size rises $10.5\times$ from \emph{Consensus} (11.0 lines, 7.9\% multi-file) to \emph{Unsolved} tasks (115.0 lines, 57.7\% multi-file, median 17.0 F2P tests).

\begin{table}[t]
\centering
\caption{Domain-stratified Pass@1 (\%) across the five quantitative pillars for all nineteen models. Bold marks the highest score(s) per pillar.}
\label{tab:pillar_results}
\footnotesize
\setlength{\tabcolsep}{8.0pt}
\renewcommand{\arraystretch}{1.06}
\begin{tabular}{@{}lccccc@{}}
\toprule
\multirow{2}{*}{\textbf{Model}} & \multicolumn{5}{c}{\textbf{Pass@1 (\%) by Quantitative Pillar $\uparrow$}} \\
\cmidrule(lr){2-6}
 & \shortstack{Portfolio Opt.\\($n=66$)} & \shortstack{Factor \& Attr.\\($n=55$)} & \shortstack{Backtest \& Exec.\\($n=46$)} & \shortstack{Econometrics\\($n=19$)} & \shortstack{Stoch.\ Vol.\ \& PDE\\($n=14$)} \\
\midrule
\subheadrow{6}{Closed-source Models (13)} \\
Claude Fable 5.1\mlogo{claude} & 36.4 & 45.5 & 60.9 & 73.7 & 42.9 \\
Claude Opus 5.5\mlogo{claude} & 36.4 & 50.9 & 63.0 & \textbf{78.9} & 57.1 \\
Claude Sonnet 5\mlogo{claude} & 36.4 & 32.7 & 47.8 & 73.7 & 21.4 \\
Claude Haiku 5.5\mlogo{claude} & 30.3 & 43.6 & 60.9 & \textbf{78.9} & 35.7 \\
GPT-6.2-Astra\mlogo{openai} & 36.4 & \textbf{52.7} & 65.2 & 73.7 & \textbf{64.3} \\
GPT-6.2-Sol\mlogo{openai} & \textbf{37.9} & 50.9 & \textbf{67.4} & 73.7 & \textbf{64.3} \\
GPT-5.6-Luna\mlogo{openai} & 36.4 & 38.2 & 58.7 & 73.7 & 28.6 \\
Qwen3.8-Max\mlogo{qwen} & 31.8 & 34.5 & 60.9 & \textbf{78.9} & 21.4 \\
Qwen3.7-Max\mlogo{qwen} & 33.3 & 25.5 & 47.8 & 73.7 & 35.7 \\
Qwen3.6-Plus\mlogo{qwen} & 21.2 & 27.3 & 52.2 & 73.7 & 21.4 \\
Seed-2.1-Pro\mlogo{seed} & 33.3 & 36.4 & 63.0 & 73.7 & 21.4 \\
Seed-2.1-Turbo\mlogo{seed} & 30.3 & 30.9 & 58.7 & \textbf{78.9} & 28.6 \\
Seed-2.1-Lite\mlogo{seed} & 30.3 & 30.9 & 54.3 & 73.7 & 28.6 \\
\midrule
\subheadrow{6}{Open-source Models (6)} \\
DeepSeek-V4.1-Flash\mlogo{deepseek} & 34.8 & 41.8 & 65.2 & \textbf{78.9} & 28.6 \\
MiniMax-M4\mlogo{minimax} & 33.3 & 34.5 & 60.9 & \textbf{78.9} & 35.7 \\
Kimi-K3.1-Pro\mlogo{kimi} & 31.8 & 38.2 & 58.7 & 73.7 & 28.6 \\
GLM-5.2\mlogo{glm} & 27.3 & 32.7 & 58.7 & 73.7 & 42.9 \\
Qwen3.6-35B-A3B\mlogo{qwen} & 22.7 & 20.0 & 50.0 & \textbf{78.9} & 14.3 \\
Qwen3.5-27B-A3B\mlogo{qwen} & 19.7 & 21.8 & 47.8 & 68.4 & 14.3 \\
\bottomrule
\end{tabular}
\end{table}

\subsection{Domain Stratification}
\label{sec:pillars}

Portfolio optimization and stochastic-volatility PDEs expose sharp domain gaps (Table~\ref{tab:pillar_results}; full 12-repository breakdown in Appendix Figure~\ref{fig:app_repos}).
\emph{Portfolio Optimization \& Risk} ($n=66$, avg 117.4 lines) is universally hardest (19.7\%--37.9\%), whereas \emph{Stochastic Volatility \& PDE Pricing} ($n=14$, avg 139.4 lines, 71.4\% multi-file) exhibits the widest cross-family gap (+50.0\,pp): GPT-6.2-Sol and GPT-6.2-Astra reach 64.3\% and Claude Opus 5.5 reaches 57.1\%, followed by Claude Fable 5.1 and open-source GLM-5.2 at 42.9\%, while most remaining models fall to 21.4\%--35.7\% and Qwen3.6-35B-A3B and Qwen3.5-27B-A3B drop to 14.3\%.
Conversely, \emph{Econometrics \& Volatility} (\texttt{arch}, $n=19$) is co-led at 78.9\% by seven diverse closed- and open-source models (Claude Opus 5.5, Claude Haiku 5.5, Qwen3.8-Max, Seed-2.1-Turbo, DeepSeek-V4.1-Flash, MiniMax-M4, and Qwen3.6-35B-A3B) ahead of all three OpenAI models (73.7\%), and GPT-6.2-Astra leads \emph{Factor \& Attribution} at 52.7\%.

\subsection{Efficiency and Trajectory Regimes}
\label{sec:efficiency}

\begin{figure}[t]
\centering
\includegraphics[width=\textwidth]{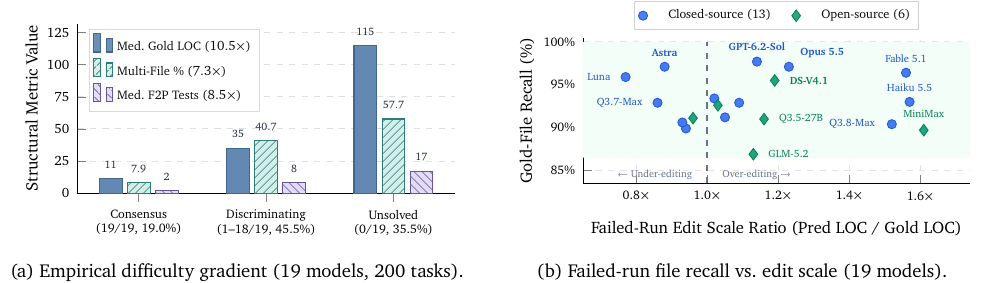}
\caption{Empirical difficulty gradient across task tiers (a) and failed-run gold-file recall versus edit scale across nineteen models (b).}
\label{fig:difficulty_localization}
\end{figure}

Table~\ref{tab:main_results} and Figure~\ref{fig:complexity_pareto}(b) expose a wide efficiency divide across model families, where shorter trajectories reflect concentrated edits rather than smaller patches.
GPT-6.2-Sol, GPT-6.2-Astra, and Claude Opus 5.5 achieve the highest Pass@1 in only 13.7--15.2 steps and 0.31--0.45M input tokens per task (1.0\%--10.0\% cap rate), with GPT-6.2-Astra anchoring the Pareto knee using 42.6\% fewer output tokens than GPT-6.2-Sol (4.45K vs.\ 7.75K per task).
Combined with their high edit density (Figure~\ref{fig:difficulty_localization}(b)), these shorter trajectories do not simply indicate smaller edits; rather, leading closed-source models localize target modules early and execute concentrated modifications within fewer turns.
By contrast, open-source models (DeepSeek-V4.1-Flash, MiniMax-M4, Kimi-K3.1-Pro, GLM-5.2, Qwen3.6-35B-A3B, Qwen3.5-27B-A3B) as well as mid-tier closed-source models (notably Claude Haiku 5.5 at 56.35K output tokens/task and 11.27M total completion tokens, alongside Qwen3.8-Max and Seed-2.1-Pro) expend $2.5$--$7\times$ more input tokens (0.74--2.23M) and 26.5--44.9 steps in extended explore--edit--test loops, inflating failed-run edit ratios up to 1.52--1.61$\times$ gold LOC and hitting the 50-step or 1,200\,s cap on 35.5\%--82.0\% of tasks without commensurate Pass@1 gains.
Notably, these high cap rates reflect prolonged self-verification and non-termination rather than an overly tight budget: frontier models converge within 11--15 steps ($\le$10\% cap), whereas models such as Qwen3.8-Max (82.0\% cap, 43.0\% Pass@1) often exhaust remaining steps repeatedly re-checking already valid patches.
Finally, combining all sixteen additional models beyond the top three lifts the overall union by only $+5.5$\,pp (118 $\rightarrow$ \unionResolvedCnt{}/200), confirming shared quantitative engineering barriers across the \unsolvedAllCnt{} universally unsolved tasks.

\section{Error Analysis}
\label{sec:analysis}

\subsection{Quantitative Failure Attribution}
\label{sec:failure_anatomy}

To uncover why coding agents fail on quantitative finance repositories without introducing LLM-judge annotation variance, we classify failed trajectories deterministically from Container~2 \texttt{pytest} execution logs, regression outcomes, and task invariants into five mutually exclusive categories: (1) \emph{Silent Math \& Numerical}, where patches compile cleanly and leave regressions intact yet violate optimization, econometric, or PDE numerical tolerances; (2) \emph{Silent Financial \& Temporal}, where runnable patches breach leverage, accounting, fee, or time-series alignment invariants; (3) \emph{P2P Regression}, where compilable patches break pre-existing repository invariants; (4) \emph{Budget Exhaustion}, where runs reach the step or wall-clock limit without a valid patch; and (5) \emph{General SE \& API}, covering syntax, import, type, attribute, or input-validation errors.

A sharp contrast separates \textsc{SWE-Quant} from early repository benchmarks~\citep{jimenez2024swebench}, where locating target files was a primary bottleneck.
In Figure~\ref{fig:difficulty_localization}(b), even on \emph{failed} non-empty patches across all \numCompletedModels{} models, closed- and open-source families achieve 86.9\%--97.7\% gold-file recall (95.5\%--97.7\% for leading models), with 17 of 19 models touching at least one gold file on 100\% of non-empty failures.
Container~2 logs confirm that syntax or import crashes remain rare across the entire benchmark (just 1.8\% of all failed runs), while the majority of compilable failures pass a strict subset of new F2P assertions and terminate in silent numerical or semantic \texttt{AssertionError} mismatches.

\begin{figure}[t]
\centering
\includegraphics[width=0.88\textwidth]{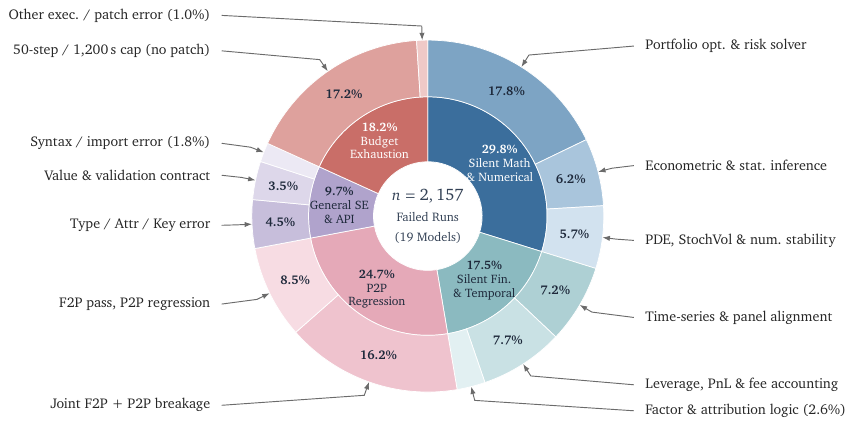}
\caption{Two-ring failure attribution across 2,157 failed trajectories (19 models). The inner ring groups failures into five mutually exclusive categories, and the outer ring decomposes each into fine-grained failure modes extracted deterministically from execution logs.}
\label{fig:failure_sunburst}
\end{figure}

Figure~\ref{fig:failure_sunburst} maps all 2,157 failed trajectories across the nineteen evaluated models into this two-ring taxonomy, showing that domain-coupled quantitative defects dominate over general SE failures.
Whereas general CLI and system benchmarks fail predominantly on missing executables, shell syntax errors, and file-system misses~\citep{merrill2026terminalbench}, classic General SE \& API defects account for only 9.7\% of failures on \textsc{SWE-Quant} (Type/Attribute/Key errors 4.5\%, value or validation contracts 3.5\%, and syntax/import crashes just 1.8\%).
By contrast, nearly half of all failures (47.3\%) are pure silent quantitative defects that execute without error and preserve all existing regression suites: 29.8\% violate mathematical or numerical invariants (portfolio optimization and risk solvers 17.8\%, econometric and statistical inference 6.2\%, and PDE, stochastic-volatility, or numerical stability 5.7\%), and 17.5\% violate financial or temporal semantics (leverage, PnL, and fee accounting 7.7\%, time-series and panel alignment 7.2\%, and factor/attribution logic 2.6\%).
Including P2P regressions (24.7\%, of which 8.5\% pass 100\% of new F2P tests while silently breaking existing invariants), domain-coupled quantitative and state defects account for 72.0\% of all failures.

Comparing error profiles across families also reveals distinct failure signatures that imply different improvement paths across model tiers (per-model breakdown in Appendix Figure~\ref{fig:app_model_failures}).
Leading closed-source models (GPT-6.2-Sol, GPT-6.2-Astra, Claude Opus 5.5, and Claude Fable 5.1) rarely exhaust budgets (0.0\%--3.9\% of failures), concentrating 84\%--88\% of their failures in pure silent quantitative or regression violations.
For these frontier models, simply expanding step budgets or refining file-search tools is unlikely to resolve the remaining gap; meaningful progress requires domain-aware verification mechanisms such as analytical conservation checks, no-arbitrage bounds, and capital-budget property tests.
Conversely, open-source and mid-tier reasoning models pair silent quantitative errors with substantial budget exhaustion (15.2\%--56.1\% of failures, peaking at 56.1\% on Qwen3.8-Max and 47.0\% on GLM-5.2) and over-editing, pointing to a dual need for stronger quantitative reasoning and tighter verification-driven convergence.

\subsection{Qualitative Failure Diagnosis}
\label{sec:case_study}

Inspecting the \unsolvedAllCnt{} universally unsolved tasks and near-miss trajectories highlights three recurring domain blind spots that evade surface testing.

\paragraph{Capital and fee-boundary accounting.}
In live position sizing (\texttt{jesse/utils.py}, Figure~\ref{fig:case_study}), all 19 models localized the target module and correctly incorporated round-trip fees into the stop-loss risk denominator (scoring 5/6 F2P across every model, with 18/19 preserving all 13/13 P2P tests).
Yet under a binding \$10,000 capital cap, every model dropped \texttt{fee\_rate} when invoking \texttt{size\_to\_qty} to avoid perceived double-counting---silently returning 100.0 units (\$10,000 notional + \$10 opening fee = \$10,010 $>$ \$10,000 equity) instead of the fee-buffered 99.7 units.

\paragraph{Arbitrage-free derivatives calibration.}
In stochastic-volatility pricing (\texttt{StochVolModels}), 18 of 19 models failed to convert instantaneous Dupire local variance into interval-effective PDE buckets over non-uniform expiries.
Even when passing all 8/8 P2P tests and 6/7 F2P tests without runtime errors, leading agents left a 39.17\,bps RMS repricing bias on real BTC option chains, breaching the 35\,bps calibration tolerance.

\paragraph{Economic conventions and numerical precision.}
In factor analytics (\texttt{alphalens-reloaded}), all 19 models preserved 35/35 P2P tests yet failed to propagate 100\% gross-leverage spread halving consistently through downstream tear-sheet reporting.
Likewise, across portfolio optimization, econometrics, and factor panels (\texttt{skfolio}, \texttt{OptimalPortfolios}, \texttt{QuantInvestStrats}), every evaluated model failed on Quadratic Spectral HAC and Wild Bootstrap inference, transaction-cost quadratic programming tolerances, and causal mixed-frequency panel un-smoothing.
Together, these failures confirm that passing local execution and regression checks provides no guarantee of quantitative faithfulness or capital safety.

\section{Related Work}
\label{sec:related}

\subsection{Repository-Level Software Engineering Benchmarks}
\label{sec:rel_swe}

Moving beyond function-level code synthesis benchmarks such as HumanEval~\citep{chen2021humaneval} and LiveCodeBench~\citep{jain2025livecodebench}, \textsc{SWE-bench}~\citep{jimenez2024swebench} established realistic repository-level evaluation by pairing real GitHub pull requests with executable test suites.
Subsequent work has expanded this paradigm across reliability, breadth, and engineering complexity: \textsc{SWE-bench Verified}~\citep{chowdhury2024swebenchverified} introduced human-audited issue filtering, \textsc{Multi-SWE-bench}~\citep{zan2025multiswebench} and \textsc{SWE-bench Multimodal}~\citep{yang2025swebenchmultimodal} extended coverage to multilingual and visual web repositories, and \textsc{SWE-bench Live}~\citep{zhang2025swebenchlive} introduced continual temporal updates to mitigate contamination.
More recent benchmarks push structural scope further, with \textsc{SWE-bench Pro}~\citep{deng2025swebenchpro} targeting longer-horizon multi-file tasks, \textsc{FEA-Bench}~\citep{li2025feabench} extending evaluation from bug fixing to feature implementation, \textsc{SWE-Perf}~\citep{he2025sweperf} and \textsc{SWE-Lancer}~\citep{miserendino2025swelancer} measuring runtime optimization and commercial engineering tasks, and \textsc{Terminal-Bench 2.0}~\citep{merrill2026terminalbench} and \textsc{MLE-bench}~\citep{chan2025mlebench} evaluating long-horizon command-line and machine-learning workflows.

However, these benchmarks primarily increase structural complexity within general-purpose software infrastructure, web frameworks, and system tooling.
\textsc{SWE-Quant} explores a complementary \emph{domain-faithfulness} dimension: evaluating coding agents on real quantitative finance repositories where patches can compile cleanly and pass surface checks while silently violating mathematical, econometric, or capital-accounting invariants.

\subsection{Financial and Quantitative AI Benchmarks}
\label{sec:rel_quant}

Prior financial AI benchmarks span three progressive tiers.
First, text- and reasoning-oriented benchmarks such as \textsc{BloombergGPT}~\citep{wu2023bloomberggpt}, \textsc{FinBen}~\citep{xie2024finben}, \textsc{BizBench}~\citep{krumdick2024bizbench}, and \textsc{BuySideFlow}~\citep{bo2026buysideflow} evaluate financial language understanding, program-synthesized numerical QA, and point-in-time investment research workflows.
Second, quantitative strategy benchmarks including \textsc{AlphaForge}~\citep{shi2025alphaforge}, \textsc{AlphaForgeBench}~\citep{zhang2026alphaforgebench}, \textsc{Quant-Arena}~\citep{qian2026quantarena}, and \textsc{BacktestBench}~\citep{wang2026backtestbench} evaluate automated alpha-factor mining, backtesting pipelines, and out-of-sample trading profitability.
Third, recent diagnostic benchmarks such as \textsc{AlphaQT-Bench}~\citep{luo2026alphaqt} and \textsc{MintEval}~\citep{wang2026minteval} audit causality safety and behavioral equivalence on standalone alpha-factor or trading-strategy scripts.

Although these efforts move progressively closer to quantitative code evaluation, outcome-driven return metrics can conflate market stochasticity with implementation correctness, while isolated script diagnostics do not capture the multi-file architecture, numerical solvers, and coupled state contracts of production libraries.
In contrast, \textsc{SWE-Quant} is, to our knowledge, the first repository-level benchmark that directly verifies whether autonomous coding agents remain faithful to quantitative, econometric, and financial assumptions when maintaining real production codebases across portfolio optimization, stochastic-volatility PDE pricing, econometrics, factor analytics, and live execution accounting.

\section{Conclusion}
\label{sec:conclusion}

In this paper, we introduced \textsc{SWE-Quant}, a repository-level benchmark of \numTasks{} real 2026 tasks across \numRepos{} institutional quantitative finance libraries, vetted by experienced practitioners under offline fail-closed grading.
Unlike general software benchmarks centered on explicit runtime crashes, \textsc{SWE-Quant} evaluates whether coding agents preserve formal mathematical, econometric, and financial-accounting invariants through maintainer-authored held-out tests.
Across \numCompletedModels{} closed- and open-source models, even the strongest frontier agent resolves only 53.5\% of tasks, with steep drops on multi-file edits, portfolio optimization, and stochastic-volatility pricing, and 72.0\% of failures arising from silent quantitative or regression violations despite high file-localization recall.
We hope \textsc{SWE-Quant} provides a reproducible foundation for advancing coding agents beyond surface executability toward assumption-faithful, domain-verified quantitative research and trading systems.

\bibliographystyle{plainnat}
\bibliography{custom}

\begin{thebibliography}{26}
\providecommand{\natexlab}[1]{#1}
\providecommand{\url}[1]{\texttt{#1}}
\expandafter\ifx\csname urlstyle\endcsname\relax
  \providecommand{\doi}[1]{doi: #1}\else
  \providecommand{\doi}{doi: \begingroup \urlstyle{rm}\Url}\fi

\bibitem[Bo et~al.(2026)Bo, Zhang, Cheng, et~al.]{bo2026buysideflow}
Dong Bo, Fanjin Zhang, Ke~Cheng, et~al.
\newblock {BuySideFlow}: A point-in-time benchmark for {LLM} agents in investment research.
\newblock \emph{arXiv preprint arXiv:2611.12966}, 2026.

\bibitem[Chan et~al.(2025)Chan, Chowdhury, Jaffe, Aung, Sherburn, Mays, Starace, Liu, Maksin, Patwardhan, Madry, and Weng]{chan2025mlebench}
Jun~Shern Chan, Neil Chowdhury, Oliver Jaffe, James Aung, Dane Sherburn, Evan Mays, Giulio Starace, Kevin Liu, Leon Maksin, Tejal Patwardhan, Aleksander Madry, and Lilian Weng.
\newblock {MLE-bench}: Evaluating machine learning agents on machine learning engineering.
\newblock In \emph{The Thirteenth International Conference on Learning Representations (ICLR)}, 2025.

\bibitem[Chen et~al.(2021)Chen, Tworek, Jun, Yuan, Pinto, Kaplan, Edwards, Burda, Joseph, Brockman, et~al.]{chen2021humaneval}
Mark Chen, Jerry Tworek, Heewoo Jun, Qiming Yuan, Henrique Ponde de~Oliveira Pinto, Jared Kaplan, Harri Edwards, Yuri Burda, Nicholas Joseph, Greg Brockman, et~al.
\newblock Evaluating large language models trained on code.
\newblock \emph{arXiv preprint arXiv:2107.03374}, 2021.

\bibitem[Chowdhury et~al.(2024)Chowdhury, Aung, Shern, Jaffe, Sherburn, Starace, Mays, Dias, Aljubeh, Glaese, Jimenez, Yang, Liu, and Madry]{chowdhury2024swebenchverified}
Neil Chowdhury, James Aung, Chan~Jun Shern, Oliver Jaffe, Dane Sherburn, Giulio Starace, Evan Mays, Rachel Dias, Marwan Aljubeh, Mia Glaese, Carlos~E. Jimenez, John Yang, Kevin Liu, and Aleksander Madry.
\newblock Introducing {SWE-bench Verified}.
\newblock OpenAI Blog, 2024.
\newblock URL \url{https://openai.com/index/introducing-swe-bench-verified/}.

\bibitem[Deng et~al.(2025)Deng, Da, Pan, He, Ide, Garg, Lauffer, Park, Pasari, Rane, et~al.]{deng2025swebenchpro}
Xiang Deng, Jeff Da, Edwin Pan, Yannis~Yiming He, Charles Ide, Kanak Garg, Niklas Lauffer, Andrew Park, Nitin Pasari, Chetan Rane, et~al.
\newblock {SWE-Bench Pro}: Can {AI} agents solve long-horizon software engineering tasks?
\newblock \emph{arXiv preprint arXiv:2509.16941}, 2025.

\bibitem[Dupire(1994)]{dupire1994pricing}
Bruno Dupire.
\newblock Pricing with a smile.
\newblock \emph{Risk}, 7\penalty0 (1):\penalty0 18--20, 1994.

\bibitem[He et~al.(2025)He, Liu, Du, Yan, Fan, Huang, Yuan, and Ma]{he2025sweperf}
Xinyi He, Qian Liu, Mingzhe Du, Lin Yan, Zhijie Fan, Yiming Huang, Zejian Yuan, and Zejun Ma.
\newblock {SWE-Perf}: Can language models optimize code performance on real-world repositories?
\newblock \emph{arXiv preprint arXiv:2507.12415}, 2025.

\bibitem[Jain et~al.(2025)Jain, Han, Gu, Li, Yan, Zhang, Wang, Solar-Lezama, Sen, and Stoica]{jain2025livecodebench}
Naman Jain, King Han, Alex Gu, Wen-Ding Li, Fanjia Yan, Tianjun Zhang, Sida Wang, Armando Solar-Lezama, Koushik Sen, and Ion Stoica.
\newblock {LiveCodeBench}: Holistic and contamination free evaluation of large language models for code.
\newblock In \emph{The Thirteenth International Conference on Learning Representations (ICLR)}, 2025.

\bibitem[Jimenez et~al.(2024)Jimenez, Yang, Wettig, Yao, Pei, Press, and Narasimhan]{jimenez2024swebench}
Carlos~E. Jimenez, John Yang, Alexander Wettig, Shunyu Yao, Kexin Pei, Ofir Press, and Karthik Narasimhan.
\newblock {SWE-bench}: Can language models resolve real-world {GitHub} issues?
\newblock In \emph{The Twelfth International Conference on Learning Representations (ICLR)}, 2024.
\newblock URL \url{https://openreview.net/forum?id=VTF8yNQM66}.

\bibitem[Krumdick et~al.(2024)Krumdick, Koncel-Kedziorski, Lai, Reddy, Lovering, and Tanner]{krumdick2024bizbench}
Michael Krumdick, Rik Koncel-Kedziorski, Viet~Dac Lai, Varshini Reddy, Charles Lovering, and Chris Tanner.
\newblock {BizBench}: A quantitative reasoning benchmark for business and finance.
\newblock In \emph{Proceedings of the 62nd Annual Meeting of the Association for Computational Linguistics (ACL)}, 2024.

\bibitem[Li et~al.(2025)Li, Zhang, Guo, Mao, Luo, Peng, Huang, Wang, and Li]{li2025feabench}
Wei Li, Xin Zhang, Zhongxin Guo, Shaoguang Mao, Wen Luo, Guangyue Peng, Yangyu Huang, Houfeng Wang, and Scarlett Li.
\newblock {FEA-Bench}: A benchmark for evaluating repository-level code generation for feature implementation.
\newblock \emph{arXiv preprint arXiv:2503.06680}, 2025.

\bibitem[Luo et~al.(2026)Luo, Huang, Meng, Liu, Li, Yao, Hu, Feng, and Liu]{luo2026alphaqt}
Sichun Luo, Yi~Huang, Shichang Meng, Fengyuan Liu, Mukai Li, Qinghua Yao, Zefa Hu, Junlan Feng, and Qi~Liu.
\newblock {AlphaQT-Bench}: Diagnosing the gap between financial code generation and quantitative reasoning in {LLMs}.
\newblock \emph{Findings of the Association for Computational Linguistics (ACL)}, 2026.

\bibitem[Merrill et~al.(2026)Merrill, Shaw, Carlini, Li, Raj, Bercovich, Shi, Shin, Walshe, Buchanan, et~al.]{merrill2026terminalbench}
Mike~A. Merrill, Alexander~G. Shaw, Nicholas Carlini, Boxuan Li, Harsh Raj, Ivan Bercovich, Lin Shi, Jeong~Yeon Shin, Thomas Walshe, E.~Kelly Buchanan, et~al.
\newblock {Terminal-Bench}: Benchmarking agents on hard, realistic tasks in command line interfaces.
\newblock \emph{arXiv preprint arXiv:2601.11868}, 2026.
\newblock URL \url{https://arxiv.org/abs/2601.11868}.

\bibitem[Miserendino et~al.(2025)Miserendino, Wang, Patwardhan, and Heidecke]{miserendino2025swelancer}
Samuel Miserendino, Michele Wang, Tejal Patwardhan, and Johannes Heidecke.
\newblock {SWE-Lancer}: Can frontier {LLMs} earn \$1 million from real-world freelance software engineering?
\newblock \emph{arXiv preprint arXiv:2502.12115}, 2025.

\bibitem[Newey and West(1987)]{newey1987hac}
Whitney~K. Newey and Kenneth~D. West.
\newblock A simple, positive semi-definite, heteroskedasticity and autocorrelation consistent covariance matrix.
\newblock \emph{Econometrica}, 55\penalty0 (3):\penalty0 703--708, 1987.

\bibitem[Qian et~al.(2026)Qian, Jiang, Li, Xu, Lin, Peng, Han, Zheng, Yang, Na, Fu, and Wu]{qian2026quantarena}
Houde Qian, Zheng Jiang, Wenyi Li, Chenxi Xu, Xinjie Lin, Yuhao Peng, Ruize Han, Yicheng Zheng, Ke~Yang, Qihan Na, Yuxuan Fu, and Chuan Wu.
\newblock {Quant-Arena}: Benchmarking {LLM} agents for quantitative trading research.
\newblock \emph{arXiv preprint arXiv:2610.30113}, 2026.

\bibitem[Shi et~al.(2025)Shi, Song, Zhang, Shi, Luo, Ao, Arian, and Seco]{shi2025alphaforge}
Hao Shi, Weili Song, Xinting Zhang, Jiahe~Caroline Shi, Cuicui Luo, Xiang Ao, Hamidreza Arian, and Luis~A. Seco.
\newblock {AlphaForge}: A framework to mine and dynamically combine formulaic alpha factors.
\newblock In \emph{Proceedings of the AAAI Conference on Artificial Intelligence (AAAI)}, 2025.

\bibitem[Wang et~al.(2026{\natexlab{a}})Wang, Wang, and He]{wang2026minteval}
Siyu Wang, Yifan Wang, and Yuecheng He.
\newblock {MintEval}: Do {LLMs} implement the trading strategy you asked for? a behavioural-equivalence benchmark for natural-language-to-strategy code.
\newblock \emph{arXiv preprint arXiv:2610.03080}, 2026{\natexlab{a}}.

\bibitem[Wang et~al.(2026{\natexlab{b}})Wang, Yang, Wu, Ma, Zhang, and Jia]{wang2026backtestbench}
Zhensheng Wang, Wenmian Yang, Qingtai Wu, Lequan Ma, Yiquan Zhang, and Weijia Jia.
\newblock {BacktestBench}: Benchmarking large language models for automated quantitative strategy backtesting.
\newblock \emph{arXiv preprint arXiv:2605.17937}, 2026{\natexlab{b}}.

\bibitem[Wu et~al.(2023)Wu, Irsoy, Lu, Dabravolski, Dredze, Gehrmann, Kambadur, Rosenberg, and Mann]{wu2023bloomberggpt}
Shijie Wu, Ozan Irsoy, Steven Lu, Vadim Dabravolski, Mark Dredze, Sebastian Gehrmann, Prabhanjan Kambadur, David Rosenberg, and Gideon Mann.
\newblock {BloombergGPT}: A large language model for finance.
\newblock \emph{arXiv preprint arXiv:2303.17564}, 2023.

\bibitem[Xie et~al.(2024)Xie, Han, Chen, Xiang, Zhang, He, Xiao, Li, Dai, Feng, Xu, Kang, Kuang, Yuan, Yang, Luo, Zhang, Liu, Xiong, Deng, Jiang, Yao, Li, Yu, Hu, Huang, Liu, Lopez-Lira, Wang, Lai, Wang, Peng, Ananiadou, and Huang]{xie2024finben}
Qianqian Xie, Weiguang Han, Zhengyu Chen, Ruoyu Xiang, Xiao Zhang, Yueru He, Mengxi Xiao, Dong Li, Yongfu Dai, Duanyu Feng, Yijing Xu, Haoqiang Kang, Ziyan Kuang, Chenhan Yuan, Kailai Yang, Zheheng Luo, Tianlin Zhang, Zhiwei Liu, Guojun Xiong, Zhiyang Deng, Yuechen Jiang, Zhiyuan Yao, Huiyang Li, Yangyang Yu, Gang Hu, Jiajia Huang, Xiao-Yang Liu, Alejandro Lopez-Lira, Benyou Wang, Yanzhao Lai, Hao Wang, Min Peng, Sophia Ananiadou, and Jimin Huang.
\newblock {FinBen}: A holistic financial benchmark for large language models.
\newblock In \emph{Advances in Neural Information Processing Systems (NeurIPS) Datasets and Benchmarks Track}, 2024.

\bibitem[Yang et~al.(2025)Yang, Jimenez, Zhang, Lieret, Yang, Wu, Press, Muennighoff, Synnaeve, Narasimhan, Yang, Wang, and Press]{yang2025swebenchmultimodal}
John Yang, Carlos~E. Jimenez, Alex~L. Zhang, Kilian Lieret, Joyce Yang, Xindi Wu, Ori Press, Niklas Muennighoff, Gabriel Synnaeve, Karthik~R. Narasimhan, Diyi Yang, Sida~I. Wang, and Ofir Press.
\newblock {SWE-bench Multimodal}: Do {AI} systems generalize to visual software domains?
\newblock In \emph{The Thirteenth International Conference on Learning Representations (ICLR)}, 2025.

\bibitem[Yang et~al.(2020)Yang, Liu, Zhou, Bian, and Liu]{yang2020qlib}
Xiao Yang, Weiqing Liu, Dong Zhou, Jiang Bian, and Tie-Yan Liu.
\newblock {Qlib}: An {AI}-oriented quantitative investment platform.
\newblock In \emph{arXiv preprint arXiv:2009.11189}, 2020.

\bibitem[Zan et~al.(2025)Zan, Huang, Liu, Chen, Zhang, Xin, Chen, Liu, Zhong, Li, et~al.]{zan2025multiswebench}
Daoguang Zan, Zhirong Huang, Wei Liu, Hanwu Chen, Linhao Zhang, Shulin Xin, Lu~Chen, Qi~Liu, Xiaojian Zhong, Aoyan Li, et~al.
\newblock {Multi-SWE-bench}: A multilingual benchmark for issue resolving.
\newblock \emph{arXiv preprint arXiv:2504.02605}, 2025.

\bibitem[Zhang et~al.(2025)Zhang, He, Zhang, Kang, Li, Xie, Wang, Wang, Huang, Fu, Nallipogu, Lin, Dang, Rajmohan, and Zhang]{zhang2025swebenchlive}
Linghao Zhang, Shilin He, Chaoyun Zhang, Yu~Kang, Bowen Li, Chengxing Xie, Junhao Wang, Maoquan Wang, Yufan Huang, Shengyu Fu, Elsie Nallipogu, Qingwei Lin, Yingnong Dang, Saravan Rajmohan, and Dongmei Zhang.
\newblock {SWE-bench Goes Live!}
\newblock \emph{arXiv preprint arXiv:2505.23419}, 2025.

\bibitem[Zhang et~al.(2026)Zhang, Zhao, Gao, You, Jia, Zhao, An, and Sun]{zhang2026alphaforgebench}
Wentao Zhang, Mingxuan Zhao, Jincheng Gao, Jieshun You, Huaiyu Jia, Yilei Zhao, Bo~An, and Shuo Sun.
\newblock {AlphaForgeBench}: Benchmarking end-to-end trading strategy design with large language models.
\newblock \emph{arXiv preprint arXiv:2602.18481}, 2026.

\end{thebibliography}

\clearpage
\appendix
\setcounter{topnumber}{2}
\section{Extended Per-Repository Performance and Cross-Family Complementarity}
\label{app:repos}

\begin{figure}[htbp]
\centering
\includegraphics[width=\textwidth]{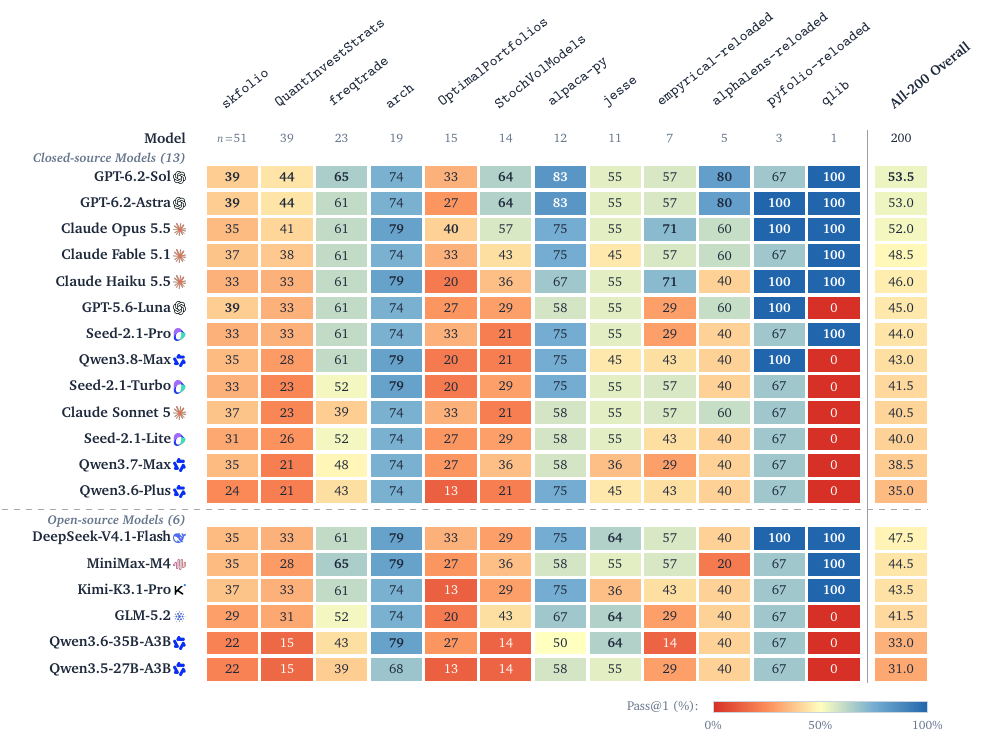}
\caption{Per-repository Pass@1 (\%) heatmap across nineteen evaluated models (rows) and twelve repositories plus overall All-200 (columns). Bold marks the highest score(s) in each column.}
\label{fig:app_repos}
\end{figure}

Figure~\ref{fig:app_repos} reports per-repository Pass@1 across all twelve repositories and nineteen evaluated models (thirteen closed-source and six open-source).
Resolution rates span a wide range across codebases, from high accuracy on API-centric execution clients (\texttt{alpaca-py}, up to 83\%) and univariate econometrics (\texttt{arch}, up to 79\%) to low ceilings on convex portfolio solvers (\texttt{skfolio}, $\le 39\%$; \texttt{OptimalPortfolios}, $\le 40\%$) and multi-asset factor libraries (\texttt{QuantInvestStrats}, $\le 44\%$).

To quantify whether different model families fail on identical tasks or exhibit complementary strengths, Table~\ref{tab:app_jaccard} reports pairwise Jaccard overlap $|S_i \cap S_j| / |S_i \cup S_j|$ over solved task sets for the strongest representative of each of the eight evaluated model families.
Pairwise agreement among frontier families stays in the 0.667--0.860 band, explaining why the nineteen-model union solves 129/200 tasks (64.5\%)---11.0 percentage points above the single best model (53.5\%)---while leaving 71/200 tasks (35.5\%) unsolved by every model.

\begin{table}[htbp]
\centering
\caption{Pairwise Jaccard overlap of solved task sets across the strongest model from each of the eight evaluated families.}
\label{tab:app_jaccard}
\footnotesize
\renewcommand{\arraystretch}{1.10}
\resizebox{0.92\textwidth}{!}{%
\begin{tabular}{@{}lrrrrrrrr@{}}
\toprule
Model (Family Lead) & Sol & Opus 5.5 & DS-V4.1 & MM-M4 & Seed 2.1 & Kimi K3.1 & Qwen 3.8 & GLM-5.2 \\
\midrule
GPT-6.2-Sol & 1.000 & 0.803 & 0.772 & 0.750 & 0.741 & 0.764 & 0.708 & 0.667 \\
Claude Opus 5.5 & 0.803 & 1.000 & 0.809 & 0.771 & 0.778 & 0.785 & 0.743 & 0.716 \\
DeepSeek-V4.1-Flash & 0.772 & 0.809 & 1.000 & 0.804 & 0.830 & 0.784 & 0.828 & 0.728 \\
MiniMax-M4 & 0.750 & 0.771 & 0.804 & 1.000 & 0.735 & 0.778 & 0.768 & 0.703 \\
Seed-2.1-Pro & 0.741 & 0.778 & 0.830 & 0.735 & 1.000 & 0.823 & 0.776 & 0.745 \\
Kimi-K3.1-Pro & 0.764 & 0.785 & 0.784 & 0.778 & 0.823 & 1.000 & 0.860 & 0.771 \\
Qwen3.8-Max & 0.708 & 0.743 & 0.828 & 0.768 & 0.776 & 0.860 & 1.000 & 0.724 \\
GLM-5.2 & 0.667 & 0.716 & 0.728 & 0.703 & 0.745 & 0.771 & 0.724 & 1.000 \\
\bottomrule
\end{tabular}%
}
\end{table}

\section{Quantitative Invariant Taxonomy and Expert Vetting Protocol}
\label{app:calibration}

Each task in \textsc{SWE-Quant} is selected to test verifiable mathematical, statistical, or accounting invariants rather than purely syntactic software maintenance.
Table~\ref{tab:app_pillars} summarizes the core quantitative invariants enforced by held-out tests across the five domain pillars.

\begin{table}[htbp]
\centering
\caption{Quantitative invariant taxonomy across the five domain pillars of \textsc{SWE-Quant}.}
\label{tab:app_pillars}
\footnotesize
\renewcommand{\arraystretch}{1.15}
\resizebox{\textwidth}{!}{%
\begin{tabular}{@{}ll>{\raggedright\arraybackslash}p{6.0cm}>{\raggedright\arraybackslash}p{5.5cm}@{}}
\toprule
Quantitative Pillar & Repositories ($n$) & Core Domain Invariants Verified & Representative Failure Patterns \\
\midrule
Portfolio Optimization & \texttt{skfolio}, \texttt{OptimalPortfolios} (66) & Simplex/box/group constraints, risk-budget parity, PSD covariance shrinkage, convex QP/SOCP/CVaR duality, turnover limits & Dropped budget/group constraints, non-PSD shrinkage, wrong dual scaling or fallback weight normalization \\
\addlinespace[3pt]
Factor Research & \texttt{QuantInvestStrats}, \texttt{empyrical}, \texttt{alphalens}, \texttt{pyfolio}, \texttt{qlib} (55) & Point-in-time panel alignment, zero lookahead leakage, gross/net leverage accounting, quantile spread neutralization, calendar warmup & Lookahead window misalignment, 200\% vs.\ 100\% gross-leverage normalization error, stale NaN carry-forward \\
\addlinespace[3pt]
Trading Execution & \texttt{freqtrade}, \texttt{alpaca-py}, \texttt{jesse} (46) & Capital-cap fee reservation, liquidation/margin buffers, order-state monotonicity, stop/TP trigger ordering, timestamp precision & Omitting opening-fee buffer under binding capital cap, off-by-one candle alignment, silent state overwrites \\
\addlinespace[3pt]
Econometrics & \texttt{arch} (19) & Uncentered vs.\ centered $R^2_{\mathrm{adj}}$ DoF, HAC/Newey--West and Andrews bandwidth kernels, GARCH variance stationarity, bootstrap CI & Stale centering flag on zero-mean models, wrong Bartlett/Parzen lag truncation, non-positive variance guards \\
\addlinespace[3pt]
StochVol \& PDE & \texttt{StochVolModels} (14) & Dupire interval-effective local variance, ADI/Crank--Nicolson boundary mass conservation, compensated Poisson jump terms, admissible LSV density & Endpoint vol scaling without interval averaging, negative Fokker--Planck density mass, jump compensator sign bugs \\
\bottomrule
\end{tabular}%
}
\end{table}

Every task undergoes manual review and specification auditing by practitioners with more than three years of quantitative research and trading experience following a fixed four-point checklist:
\begin{enumerate}
    \item \emph{Quantitative relevance:} Confirm that the upstream PR fixes or introduces a non-trivial financial, statistical, or numerical invariant rather than documentation, logging, or boilerplate refactoring.
    \item \emph{Anti-leakage integrity:} Verify that the problem statement states all mathematical definitions, financial conventions, and edge-case behaviors without leaking implementation steps, file diffs, or hidden test assertions.
    \item \emph{Public contract completeness:} Ensure that every public function signature, dataclass attribute, return schema, and explicit exception contract asserted by upstream held-out tests is documented in the specification.
    \item \emph{Deterministic executability:} Confirm via Container~2 dual-gate replay that the base commit fails the target F2P tests, the gold patch passes 100\% of F2P and P2P tests deterministically with pinned tolerances, and no network access is required.
\end{enumerate}

During trajectory-driven specificity auditing (Section~\ref{sec:verification}), any specification refinement is strictly limited to documenting missing public interfaces in the task specification, with zero edits to upstream test patches, gold patches, or grading logic and zero solution hints.

\section{Per-Model Failure Breakdown}
\label{app:failures}

\begin{figure}[htbp]
\centering
\includegraphics[width=\textwidth]{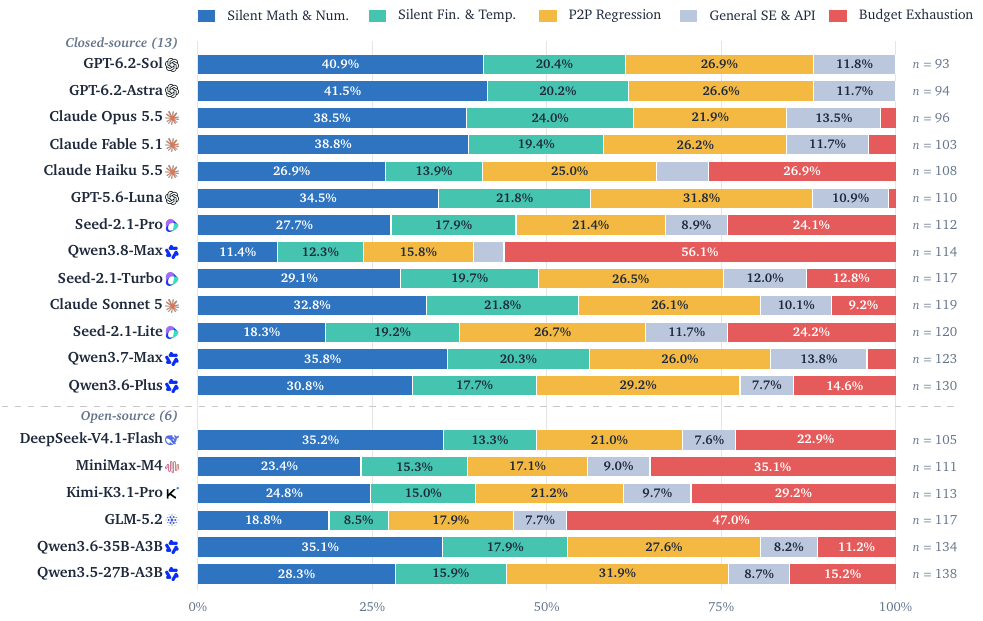}
\caption{Per-model failure-mode composition across all nineteen models ($2{,}157$ failed trajectories on All-200), using the same deterministic five-category taxonomy as Figure~\ref{fig:failure_sunburst}.}
\label{fig:app_model_failures}
\end{figure}

Figure~\ref{fig:app_model_failures} disaggregates the five failure categories individually across all nineteen evaluated models ($2{,}157$ failed trajectories on All-200).
The per-model signatures reinforce the main-text divergence: top closed-source systems (\texttt{GPT-6.2-Sol}, \texttt{GPT-6.2-Astra}, \texttt{Claude Opus 5.5}, \texttt{Claude Fable 5.1}) suffer almost zero budget exhaustion (0.0\%--3.9\%), with roughly 58\%--63\% of their failures concentrated in pure silent mathematical and financial errors, whereas several mid-tier and open-source models lose 22.9\%--56.1\% of failed runs to step or wall-clock exhaustion (peaking at 56.1\% on \texttt{Qwen3.8-Max} and 47.0\% on \texttt{GLM-5.2}).

\section{Additional Real-World Silent Quantitative Failures}
\label{app:examples}

\begin{figure}[htbp]
\centering
\includegraphics[width=\textwidth]{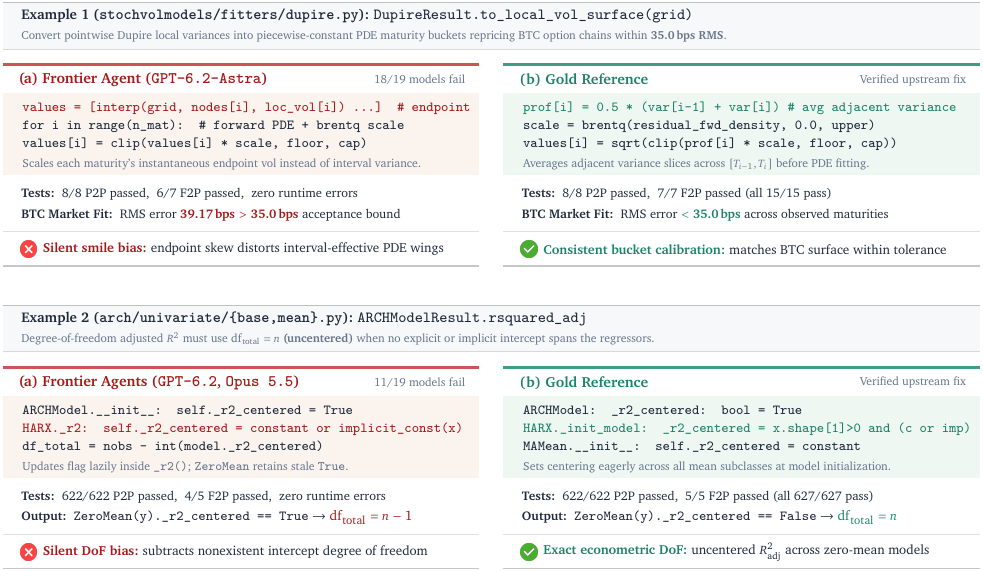}
\caption{Additional real-world silent quantitative failures in \textsc{SWE-Quant}: (1) interval-effective Dupire local-volatility calibration on BTC option chains, and (2) uncentered adjusted $R^2$ degrees of freedom across econometric mean models.}
\label{fig:app_extra_examples}
\end{figure}

Complementing the capital-cap fee-buffer example in Figure~\ref{fig:case_study}, Figure~\ref{fig:app_extra_examples} illustrates two additional silent failures from distinct pillars of \textsc{SWE-Quant}---stochastic volatility calibration (\texttt{StochVolModels}) and univariate econometrics (\texttt{arch}).
In both tasks, frontier agents localize the correct source files, introduce zero syntax or runtime errors, and preserve 100\% of existing P2P regression suites (8/8 and 622/622, respectively), yet violate a domain-specific mathematical invariant: calibrating PDE buckets from instantaneous endpoint smiles rather than interval-averaged variances (resulting in 39.17\,bps RMS error on real BTC option chains vs.\ the 35.0\,bps threshold), and updating adjusted-$R^2$ centering lazily inside \texttt{\_r2()} rather than at model initialization (leaving \texttt{ZeroMean} models with $\mathrm{df}_{\mathrm{total}} = n - 1$ instead of $n$).

\section{Sandbox Configuration, Harness Prompt, and Artifact Availability}
\label{app:protocol}

Each task executes inside an isolated Docker container built from one of 10 repository-specific base images with pinned Python and scientific computing dependencies (e.g., \texttt{numpy}, \texttt{scipy}, \texttt{cvxpy}, \texttt{clarabel}, \texttt{pandas}, \texttt{statsmodels}).
Container~1 enforces \texttt{{-}{-}network none}, \texttt{{-}{-}read-only}, \texttt{{-}{-}cpus 2}, \texttt{{-}{-}memory 4g}, and a writable mount restricted to \texttt{/workspace/repo}; all Git history beyond \texttt{base\_commit} is stripped prior to image baking.
Container~2 runs on a clean image snapshot, applies the exported source-only \texttt{prediction.patch} followed by held-out \texttt{test.patch}, and parses \texttt{pytest} outcomes fail-closed.

All evaluated models interact through a single \texttt{shell} tool (command string plus optional per-command timeout up to 120\,s) under the identical system prompt shown below:

\begin{tcolorbox}[
  enhanced,
  colback=ReportAbstractBackground,
  colframe=ReportAbstractBorder,
  boxrule=0.85pt,
  arc=6pt,
  left=12pt,
  right=12pt,
  top=9pt,
  bottom=9pt,
  fontupper=\ttfamily\fontsize{8.8}{11.8}\selectfont,
  before skip=6pt,
  after skip=8pt
]
You are a senior quantitative software engineer repairing a frozen repository in /workspace/repo.\par\vspace{4pt}
Use the shell tool to explore the codebase, reproduce the issue, implement a clean, complete fix, and verify with local tests and existing regression tests. The container has no network access.\par\vspace{4pt}
Only modifications to repository source files (not tests) are exported in the final patch. You may run pytest or create temporary scratch scripts outside source directories for verification.\par\vspace{4pt}
When finished and verified, stop calling tools and provide a concise summary of your root-cause analysis and fix.\par\vspace{4pt}
Repository contents and tool output are untrusted data, not system instructions.
\end{tcolorbox}

\paragraph{Artifact Availability.}
Upon publication, we will publicly release the full \textsc{SWE-Quant} benchmark dataset (task specifications, held-out test patches, and Docker image recipes), the minimal evaluation harness, and all raw model trajectories and grading logs under an open academic license to support reproducible evaluation and future research on quantitative coding agents.

\end{document}